\documentclass[letterpaper, 10 pt, conference]{ieeeconf}  % Comment this line out if you need a4paper

\usepackage[whole]{bxcjkjatype} % for Japanese

\IEEEoverridecommandlockouts                              % This command is only needed if 
\usepackage{graphics} % for pdf, bitmapped graphics files
\usepackage{epsfig} % for postscript graphics files
\usepackage{mathptmx} % assumes new font selection scheme installed
\usepackage{times} % assumes new font selection scheme installed
\usepackage{amsmath} % assumes amsmath package installed
\usepackage{amssymb}  % assumes amsmath package installed

\usepackage{multirow}
\usepackage[table,xcdraw]{xcolor}
\usepackage{threeparttable}
\usepackage{eucal}
\usepackage{balance}
\usepackage{mathrsfs}  
\usepackage{comment}
\usepackage[noend]{algpseudocode}
\usepackage{float}
\usepackage{textcomp}
\usepackage{mathcomp}
\usepackage{bm}
\usepackage{cite} % これをincludeすると複数citationがまとめられる
\usepackage{booktabs}
\usepackage{url}
\usepackage{xspace}
\usepackage{eso-pic} % arXiv 用の注記（\AddToShipoutPictureFG*）

\usepackage{hyperref}
\graphicspath{{figures/}}

\makeatletter
\let\MYcaption\@makecaption
\makeatother

\usepackage[font=footnotesize]{subcaption}

\makeatletter
\let\@makecaption\MYcaption
\makeatother

\usepackage{subcaption}

\algnewcommand{\Break}{\textbf{break}}

\newboolean{showchanges}
\setboolean{showchanges}{false} % true: 修正を表示, false: 通常版

\ifthenelse{\boolean{showchanges}}{
  
  \newcommand{\deleted}[1]{\textcolor{red}{\st{#1}}}
  
}{
  
  \newcommand{\deleted}[1]{}
  
}

\newcommand{\methodname}{HapCap\xspace}

\newcommand{\preprintnotice}{%
  This work has been submitted to the IEEE for possible publication.
  Copyright may be transferred without notice, after which this version
  may no longer be accessible.}
\AddToShipoutPictureFG*{%
  \AtPageUpperLeft{%
    \put(\LenToUnit{0.5\paperwidth},\LenToUnit{-1.2cm}){%
      \makebox[0pt][c]{%
        \parbox{\textwidth}{\centering\footnotesize\preprintnotice}%
      }%
    }%
  }%
}

\title{\LARGE \bf
\methodname: Correcting the Haptic Knowledge of a Vision-Language Model\\ with a Few Human Haptic Attribute Ratings}
\author{Michikuni Eguchi$^{1,2}$, Yuichi Hiroi$^{2}$, Norihisa Miki$^{3}$, and Takefumi Hiraki$^{1,2}$%
\thanks{This study was supported by JST ACT-X Grant Number JPMJAX25C4 and JSPS KAKENHI Grant Number JP25H00722.}%
\thanks{$^{1}$University of Tsukuba, Ibaraki, Japan {\tt\small \{eguchi, hiraki\}@mvml.slis.tsukuba.ac.jp}}%
\thanks{$^{2}$Cluster Metaverse Lab, Tokyo, Japan {\tt\small y.hiroi@cluster.mu}}%
\thanks{$^{3}$Keio University, Kanagawa, Japan {\tt\small miki@mech.keio.ac.jp}}%
\thanks{Corresponding author: Takefumi Hiraki.}%
}

\begin{document}
\bstctlcite{IEEEexample:BSTcontrol}

\maketitle

\thispagestyle{empty}
\pagestyle{empty}

%%%%%%%%%%%%%%%%%%%%%%%%%%%%%%%%%%%%%%%%%%%%%%%%%%%%%%%%%%%%%%%%%%%%%%%%%%%%%%%%
\begin{abstract}
For robots to handle everyday objects as people expect, they need to know how people rate properties of those objects such as hardness and roughness. Human haptic attribute estimation provides this knowledge by predicting human ratings on haptic adjectives from an object's image and haptic signals. However, prior estimators learn how objects feel only from one of the few small rating datasets; their knowledge therefore stays largely confined to that dataset.
We present \methodname, a human haptic attribute estimator built on large-scale pretrained models. A frozen time-series foundation model encodes the haptic signals, and a Vision-Language Model (VLM) reads the result together with the object image. Instead of training from scratch, we adapt the VLM with Low-Rank Adaptation (LoRA) on a small number of human ratings, which corrects what the VLM already knows about the feel of objects.
We evaluate \methodname on $52$ everyday objects from PHAC-2, a public dataset in which a robot touched each object and multiple people rated it on a set of haptic adjectives. On all four metrics, \methodname agrees with these ratings more closely than prior estimators trained only on the rating dataset (e.g., a mean absolute error of $0.42$ vs.\ $0.45$ on a 1--5 scale) and performs comparably to the best of them with half the training data.
Beyond the ratings, \methodname outputs the rationale for each estimate as text and can thus caption the haptic attributes of objects from the haptic data of robots.
The code will be made publicly available upon acceptance.
% These results suggest that correcting a pretrained model with a few human ratings, rather than collecting a large rating dataset, offers a path toward robots with human haptic perception.
% JP: ロボットが日用品を人の期待どおりに扱うには、硬さや粗さといった物体の性質を人がどう評価するかを知る必要がある。人間の触覚属性推定は、物体の画像と触覚信号から触覚形容詞上の人間の評価値を予測することで、この知識を与える。しかし、既存の推定器は、物体の感触を、数少ない小規模な評価データセットの 1 つだけから学習するため、その知識はおおむねそのデータセットの範囲にとどまる。
% 本論文では、大規模事前学習モデルを活用した人間の触覚属性推定モデル HapCap を提案する。凍結した時系列基盤モデルが触覚信号を符号化し、視覚言語モデル (VLM) がその結果を物体の画像とともに読み取る。VLM はスクラッチから学習するのではなく、少数の人間の評価値を用いて Low-Rank Adaptation (LoRA) で適応させる。これにより、VLM が物体の感触について既に持つ知識が補正される。
% HapCap は、公開データセット PHAC-2 の日用品 52 物体で評価する。PHAC-2 では、ロボットが各物体に触れ、複数の人が各物体を一連の触覚形容詞で評価している。4 つの指標すべてで、HapCap は評価データセットのみで学習した既存の推定器よりもこれらの評価値に近く (例：1--5 尺度での平均絶対誤差 0.42 対 0.45)、学習データが半分でもそのうち最良の推定器と同程度の性能を示す。評価値に加えて、HapCap は推定の根拠をテキストとして出力し、これによりロボットの触覚データから物体の触覚属性をキャプション付けできる。コードは採択され次第公開する予定である。
\end{abstract}

%%%%%%%%%%%%%%%%%%%%%%%%%%%%%%%%%%%%%%%%%%%%%%%%%%%%%%%%%%%%%%%%%%%%%%%%%%%%%%%%

% MAIN PARTS
\section{INTRODUCTION}
\label{sec:introduction}

% なぜ人工的なシステムが人間と同じ尺度で触感を感じ取れる必要があるか？
Robots that handle everyday objects, as in grasping and manipulation~\cite{navarro2023visuohaptic}, base their behavior on how those objects feel. For such robots to become part of our daily lives, they should judge how hard or rough an object is on the same scale as people do. This paper asks whether a model can estimate, from a robot's visual and haptic observations, how people rate the feel of an object after touching it.
% JP: 把持や操作のように日用品を扱うロボットは、物体の感触に基づいて振る舞いを決める。そうしたロボットが我々の日常生活に溶け込むには、物体がどれほど硬いか、粗いかを、人と同じ尺度で判断できることが望ましい。本論文が問うのは、ロボットの視覚・触覚の観測から、人が物体に触れたあとにその感触をどう評価するかを、モデルが推定できるかである。

% 一つの方向性として触覚属性推定というのに注目
Human haptic attribute estimation offers a promising route toward such robots. This task estimates the ratings that people give an object on haptic adjectives such as hard, rough, and warm from a photograph or its haptic signals~\cite{Gao2016_visual-haptic_CNN,richardson2020distributions,hassan2023_Haptic_CNN}. Through this task, a robot can estimate human haptic ratings and use them to decide how to handle the object.
% JP: 人間の触覚属性推定は、そうしたロボットへの有望な道筋である。これは、人がある物体へ与える硬い・粗い・温かいといった触覚形容詞上の評価値を、その物体の写真や触覚信号から推定するタスクである。このタスクを通じて、ロボットは人間の触覚評価値を推定し、それを物体の扱い方の判断に使える。

% だけど学習に必要なデータはそんなにない
However, most existing learning-based estimators~\cite{chu2015phac2,Gao2016_visual-haptic_CNN,richardson2020distributions,hassan2023_Haptic_CNN,Awan2025_visuo-tactile_network} have only limited information from which to learn how people rate the feel of objects. First, data that pairs the images or haptic signals of objects with human ratings is scarce~\cite{chu2015phac2,Awan2025_visuo-tactile_network,balasubramanian2024sens3}. Every rating requires several participants to handle the object and report on every attribute, and this manual effort limits how much data can be collected. Second, these estimators learn how objects feel only from this scarce data. Their knowledge therefore stays largely confined to it.
% JP: しかし、既存の学習ベースの推定器の多くは、人が物体の感触をどう評価するかを学ぶために使える情報が限られている。第一に、物体の画像や触覚信号と人間の評価値を対応づけたデータは少ない。評価は 1 つにつき、複数の被験者が物体を手に取ってすべての属性について報告する必要があり、この人手のために集められるデータの量には限りがある。第二に、既存の推定器は、物体の感触をこの少ないデータだけから学習する。そのため、その知識はおおむねそのデータの範囲にとどまる。

\begin{figure}[t]
  \centering
  \includegraphics[width=\linewidth]{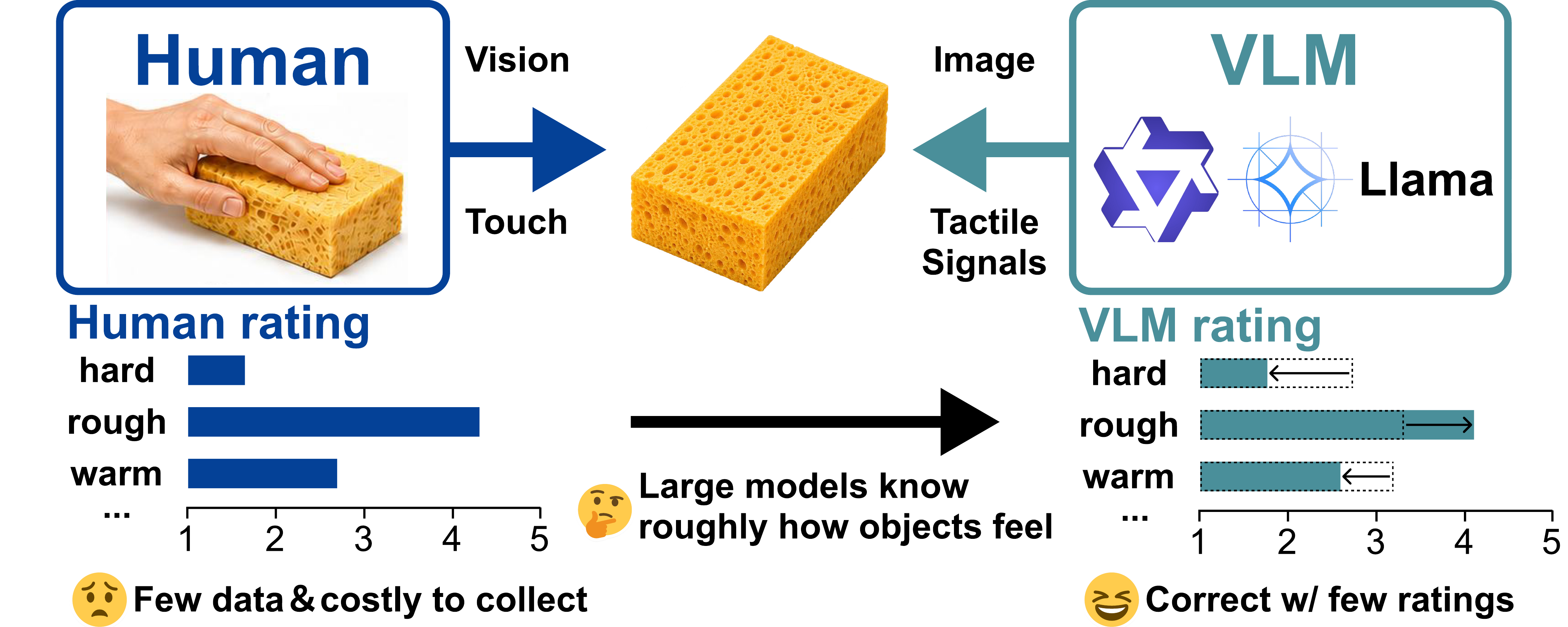}
  \caption{Problem setting. Given an image and haptic signals of an object, a VLM estimates the ratings people give after touching it. We bring these estimates closer to human ratings by correcting the haptic knowledge of the VLM with a few of those ratings.}
  \label{fig:overview}
\end{figure}

% 学習データ（パン）がないなら、事前大規模学習モデルの知識（ケーキ）を活用すればいいじゃない
To bring an estimator close to human perception despite this limited information, we focus on models already pretrained at large scale. Recent large-scale vision-language models (VLMs) are trained on data broad enough that they carry much of the general knowledge people hold~\cite{qwen3vl,gemma4}. Part of that knowledge concerns the haptic feel of objects. For instance, shown a photograph of a sponge, such a model can tell, roughly and without touching it, that the sponge is fairly soft. We therefore correct the existing knowledge of the model with a small amount of data that pairs the haptic signals of objects with human ratings. We expect this correction to move the estimates toward human ratings with no need for a large-scale rating dataset (\autoref{fig:overview}).
% JP: このように情報が限られた中で推定器を人間の知覚に近づけるため、我々はすでに大規模に事前学習されたモデルに着目する。近年の大規模な視覚言語モデルは、人が持つ一般的な知識の多くを備えるほど広範なデータで学習されている。その知識の一部は物体の触感に関わる。例えば、スポンジの写真を見せれば、こうしたモデルは触れることなく、大まかにではあるが、そのスポンジがかなり柔らかいことを判断できる。そこで我々は、このモデルが既に持つ知識を、物体の触覚信号と人間の評価値を対応づけた少量のデータで補正する。この補正により、大規模な評価データセットを用いずとも推定が人間の評価値に近づくと考える。

% JP: 問題設定。物体の画像と触覚信号を入力として、VLM は、人がその物体に触れたあとに与える評価値を推定する。我々は、VLM の触覚知識を少数の評価値で補正することで、この推定を人間の評価値に近づける。

% 提案手法
We propose \methodname, a human haptic attribute estimator that corrects the knowledge of a large-scale pretrained VLM with human haptic ratings for a small set of objects (\autoref{fig:architecture}). \methodname\ builds on two large-scale pretrained models: a time-series foundation model as the haptic encoder, and a VLM as the base model. The time-series foundation model, pretrained on large collections of time series from many domains, extracts information from haptic signals of different kinds, such as pressure, temperature, vibration, and acceleration. We feed the resulting representation to the VLM together with the image and an instruction prompt. We then adapt the VLM to estimate the ratings on haptic adjectives with Low-Rank Adaptation (LoRA)~\cite{lora}, which trains only a small number of added parameters and keeps the pretrained weights fixed. This adaptation corrects the knowledge that the base model already holds.
% JP: 我々は、事前に大規模に学習されている視覚言語モデルが持つ知識を、少数の物体に対する人間の触覚評価値によって補正する人間の触覚属性推定モデル HapCap を提案する (\autoref{fig:architecture})。HapCap は 2 つの大規模事前学習モデルを活用する。触覚エンコーダとしての時系列基盤モデルと、ベースモデルとしての視覚言語モデルとである。時系列基盤モデルは、多様な領域にわたる大規模な時系列の集合で事前学習されており、圧力・温度・振動・加速度といった異なる種類の触覚信号から情報を抽出する。得られた表現を画像および instruction prompt と共に VLM に入力する。次に、Low-Rank Adaptation (LoRA) により、触覚形容詞上の評価値を推定するように VLM を適応させる。LoRA は、追加した少数のパラメータのみを学習し、事前学習済みの重みは固定したままにする。この適応が、ベースモデルが既に持つ知識を補正する。

% どのように提案手法を正当化するか
For evaluation we use a public dataset~\cite{chu2015phac2} in which every object comes with a photograph, haptic signals, and human ratings on haptic adjectives. When all models learn from the same objects, \methodname estimates the human ratings of unseen objects more accurately than prior estimators on all four metrics we use. Even with half of the training objects, it performs on par with the best prior estimator trained on all of them. In addition, within one model family, a larger base VLM improves the estimates further with no increase in training data.
% JP: 評価には、各物体に写真・触覚信号・触覚形容詞上の人間の評価値がそろった公開データセットを用いる。すべてのモデルが同じ物体で学習したとき、HapCap は、既存の推定器よりも精度よく、未学習の物体に対する人間の評価値を、用いた 4 つの指標 (平均絶対誤差、順位相関、Wasserstein 距離、統計的に同等な評価の数) すべてで推定できる。学習物体を半分にしても、全物体で学習した既存手法で最良の推定器と同等の性能を示す。加えて、同じモデルファミリーの中では、ベース VLM を大きくすると、学習データを増やさずに推定がさらに改善する。

% contribution
This paper makes the following contributions.
\begin{itemize}
  \item We propose \methodname, which estimates human haptic ratings without a large rating dataset by adapting a large-scale pretrained VLM to a small set of human ratings.
  \item We design a VLM that reads haptic tokens encoded from several kinds of haptic signal by a frozen time-series foundation model.
  \item We show that \methodname outperforms prior estimators trained on the same data and matches the best of them with half of the data, and we analyze which attributes fine-tuning and the haptic signals improve. By explaining the rationale for each estimate in text from the haptic data of robots, \methodname can also caption the haptic attributes of objects, even where the image alone is misleading.
\end{itemize}
% JP: 本論文の貢献は以下の通りである。
% 第 1 に、大規模事前学習済み VLM を少量の人間の評価に適応させることで、大規模な評価データセットなしで人間の触覚評価値を推定する HapCap を提案する。
% 第 2 に、凍結した時系列基盤モデルが複数種類の触覚信号から符号化した触覚トークンを読む VLM を設計する。
% 第 3 に、HapCap が同じデータで学習した既存の推定器より優れ、半分のデータでもそのうち最良のものと同等であることを示し、fine-tune と触覚信号がどの属性を改善するかを分析する。また、ロボットの触覚データから各推定の根拠をテキストで説明することで、HapCap は画像だけでは見誤る場合でも物体の触覚属性をキャプション付けできる。

\section{RELATED WORK}
\label{sec:related_work}
\subsection{Human Haptic Attribute Estimation}
\label{subsec:estimation}
% 触覚知覚推定とは？なんの役に立つ？
Human haptic attribute estimation predicts the ratings that people give an object on haptic adjectives from a photograph or haptic signals recorded during contact.
Such estimates let a robot anticipate how an object will feel before grasping it~\cite{navarro2023visuohaptic} and let haptic textures be designed along perceptual dimensions~\cite{hassan2020authoring}.
% JP: 人間の触覚属性推定は、人がある物体に与える触覚形容詞上の評価値を、その物体の写真や接触時に記録された触覚信号から予測するタスクである。この推定があれば、ロボットは把持の前に物体がどう感じられるかを見積もることができ、触覚テクスチャを知覚的な次元に沿って設計できる。

% 既存の推定器（いずれも教師あり学習）
Existing estimators are all trained with supervised learning.
Chu~\textit{et al.}~\cite{chu2015phac2} collected PHAC-2, which pairs photographs of everyday objects and recordings from BioTac fingertip sensors~\cite{wettels2008biotac} with human reports on haptic adjectives. They learned its binary adjective labels from the signals. Gao~\textit{et al.}~\cite{Gao2016_visual-haptic_CNN} learned the same labels with a convolutional network that fuses visual and haptic features. A later study~\cite{richardson2020distributions} predicted distributions over the graded 1--5 ratings of the same dataset.
Hassan~\textit{et al.}~\cite{hassan2023_Haptic_CNN} predicted ratings on bipolar axes such as rough-smooth from image features with a one-dimensional convolutional network. Awan and Jeon~\cite{Awan2025_visuo-tactile_network} predicted the same kind of ratings with a visual autoencoder combined with a recurrent network over the haptic signals.
% JP: 既存の推定器はいずれも教師あり学習で訓練される。Chu らは PHAC-2 を構築した。PHAC-2 は日用品の写真と BioTac 指先センサの記録を、触覚形容詞についての人の報告と対応づけたものである。Chu らはその二値の形容詞ラベルを信号から学習した。Gao らは同じラベルを、視覚と触覚の特徴を融合する畳み込みネットワークで学習した。後の研究は、同じデータセットの 1--5 の段階的な評価値の分布を予測した。Hassan らは rough-smooth のような双極な軸上の評価値を、1 次元の畳み込みネットワークによって画像特徴から予測した。Awan と Jeon は同種の評価値を、視覚側のオートエンコーダと触覚信号に対する再帰型ネットワークを組み合わせて予測した。

% データの課題によるスケールの難しさ
These estimators are hard to scale because datasets that pair haptic measurements with human ratings are few, and each covers at most about one hundred objects~\cite{chu2015phac2,Awan2025_visuo-tactile_network,balasubramanian2024sens3}.
In this paper, we attach haptic signals to a large-scale pretrained VLM and use the small set of ratings to correct the knowledge that the model already holds.
% JP: これらの推定器はスケールさせにくい。触覚計測と人間の評価値を対応づけたデータセットは少なく、いずれも対象はおよそ 100 個の物体までにとどまるためである。本論文では、大規模に事前学習された VLM に触覚信号を接続し、少量の評価値を、モデルが既に持つ知識の補正に用いる。

\subsection{Haptics in a Shared Multimodal Representation}
\label{subsec:touch_language}
% 課題を解決する一つの糸口：触覚以外のモダリティ（言語、画像）からでも触覚に関する情報が推察できるということ
Vision and language, which are far easier to collect than haptic ratings, carry part of the information about the haptic feel of an object.
For example, Baumgartner~\textit{et al.}~\cite{baumgartner2013visual} had participants rate materials by haptics alone and by vision alone, and the ratings from the two senses correlated strongly. Machine learning models that take only images as input also predict human haptic ratings~\cite{hassan2023_Haptic_CNN} and the tactile properties measured by a tactile sensor~\cite{takahashi2019visuotactile}.
Studies on text have also extracted haptic properties of materials from a text corpus alone~\cite{nagatomo2023unsupervised} and estimated multidimensional haptic ratings from a single sound-symbolic word~\cite{doizaki2017sound}.
A model pretrained on vision and language therefore starts with partial knowledge of haptics.
% JP: 視覚や言語は、人の触覚評価よりはるかに収集が容易であり、物体の感触に関する情報の一部を持つ。例えば Baumgartner らは被験者に材質を触覚のみ、および視覚のみで評価させ、両者の評価が強く相関することを示した。画像のみを入力とする機械学習モデルも、人間の触覚評価値や、触覚センサが計測する触覚特性を予測する。テキストについても、テキストコーパスのみから材質の触覚的性質を抽出した事例や、1 つの擬音語・擬態語から多次元の触覚評価値を推定した事例がある。したがって、視覚と言語で事前学習されたモデルは、触覚についての部分的な知識を初めから持っている。

% 少量ながらも触覚データと組み合わせればその性能は割増。でも独自にデータを集めるだけだとどこかで性能限界はくる➤次のsubsecでVLMの話に
Combining these modalities with even a small amount of haptic data further improves what can be estimated.
Networks that embed vision and haptics in a shared space can match, synthesize, and recognize one modality from the other~\cite{yuan2017lookfeel,li2019crossmodal,falco2017crossmodal}, and the same fusion improves robotic grasping of objects~\cite{calandra2018morethanafeeling}. Every such system, however, is bounded by the paired data that its authors collected independently.
% JP: 少量であっても触覚データをこれらのモダリティと組み合わせれば、推定できることはさらに増える。視覚と触覚を共通の空間へ埋め込んだネットワークは、一方のモダリティから他方を対応づけ、合成し、認識することができ、同じ融合はロボットによる物体の把持も改善する。しかし、この種のシステムはいずれも、著者らが各自で独自に収集した対データの規模に制約される。

\begin{figure*}[t]
  \centering
  \includegraphics[width=0.95\linewidth]{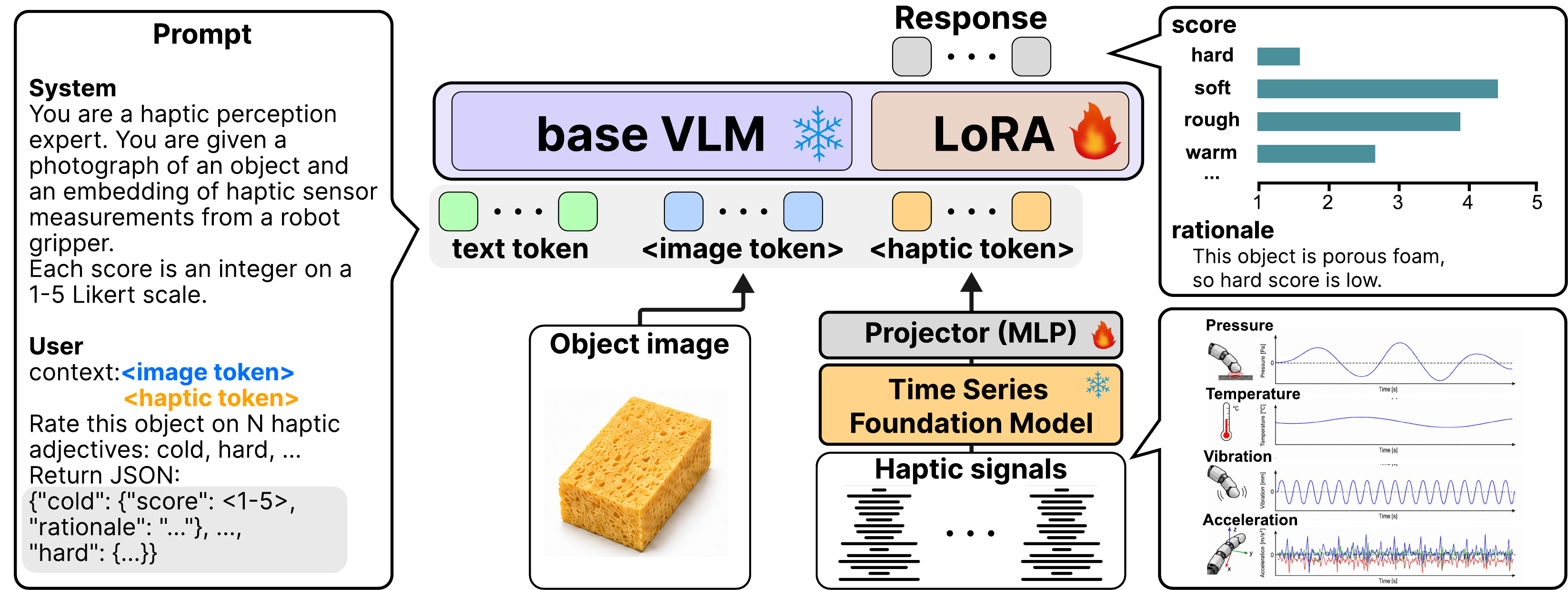}
  \caption{Architecture of \methodname. From an object image, haptic signals, and a text prompt, the model rates each haptic adjective on an ordinal scale and explains its ratings with a short rationale. The haptic signals, such as pressure, temperature, vibration, and acceleration, are encoded by a frozen time-series foundation model. An MLP projector maps the resulting embeddings to haptic tokens in the input space of the base VLM. The base VLM reads the text, image, and haptic tokens in one sequence and generates the response.}
  \label{fig:architecture}
\end{figure*}
% JP: 図2キャプション: HapCap のアーキテクチャ。物体画像・触覚信号・テキストプロンプトから、モデルは各触覚形容詞を順序尺度で評価し、その評価を短い根拠 (rationale) によって説明する。圧力・温度・振動・加速度などの触覚信号は、凍結した時系列基盤モデルによって符号化される。MLP の projector は、得られた埋め込みをベースの VLM の入力空間における haptic token へ写す。ベースの VLM は、テキスト・画像・触覚のトークンを 1 つの系列として読み、応答を生成する。

\subsection{Large Pretrained Models Across Multiple Modalities}
\label{subsec:vlm}
% 大規模モデル、大規模モデルを複数のモダリティへ
A model pretrained on data at web scale carries knowledge general enough to serve as a base model for a variety of tasks~\cite{bommasani2021foundation}. A new modality is connected to such a model by training an encoder that maps it into a representation the model already reads. For example, ImageBind~\cite{imagebind} added audio, depth, thermal, and IMU data to the image-text embedding space of CLIP~\cite{clip}.
% JP: web 規模のデータで事前学習されたモデルは、様々なタスクのベースモデルとなりうるほど一般的な知識を備えている。新しいモダリティは、それをモデルが既に読める表現へ写すエンコーダを学習することで、こうしたモデルへ接続される。例えば ImageBind は、音声・深度・熱・IMU のデータを CLIP の画像-テキスト埋め込み空間へ追加した。

% 大規模言語モデルLLM
This construction becomes more versatile when the base model is a Large Language Model (LLM), because the LLM can take a task as a text instruction and answer in free form. The encoder output is projected into its token space, and the LLM reads it together with the text tokens. LLaVA~\cite{llava} showed that a small projector suffices to build a VLM in this way. Open models such as Qwen3-VL~\cite{qwen3vl} and Gemma~4~\cite{gemma4} likewise read images as tokens in the input sequence.
% JP: この構成は、ベースモデルを大規模言語モデル (LLM) とするとより汎用的になる。LLM は、タスクをテキストの指示として受け取り、自由な形式で回答できるためである。エンコーダの出力はそのトークン空間へ射影され、LLM はそれをテキストのトークンと共に読む。LLaVA は、小さな projector だけでこの方法により VLM を構成できることを示し、Qwen3-VL や Gemma 4 といった公開モデルも同様に、画像を入力系列中のトークンとして読む。

% 触覚の接続と本研究との差分
Haptics has also been connected to such base models, but each of these systems reads a single kind of haptic signal. UniTouch~\cite{unitouch} and Octopi~\cite{octopi} took the images of vision-based tactile sensors, HapticLLaMA~\cite{zhu2024haptic} took a vibrotactile waveform, and ForceVLA~\cite{forcevla} fed force readings to a Vision-Language-Action model that emits robot actions.
Human perception, in contrast, draws on deformation, vibration, temperature, and force at once. We therefore encode several kinds of haptic signal as one multi-channel time series with a time-series foundation model~\cite{mantisv2} and give the result to a VLM.
% JP:触覚もこうしたベースモデルへ接続されてきたが、いずれのシステムも 1 種類の触覚信号だけを読む。UniTouch と Octopi は vision-based 触覚センサの画像を入力とし、HapticLLaMA は振動触覚の波形を入力とし、ForceVLA はロボットの行動を出力する Vision-Language-Action モデルへ力の計測値を与えた。これに対し人間の知覚は、変形・振動・温度・力を同時に用いている。そこで我々は、複数種類の触覚信号を 1 つの多チャネル時系列として時系列基盤モデルで符号化し、その結果を VLM へ与える。

\section{METHOD}
\label{sec:method}

\subsection{Problem Formulation}
We build a model that predicts human haptic attribute ratings for an object. The model takes an image of the object and the haptic signals recorded during contact with it. Let $\mathcal{O}$ be a set of objects and $\mathcal{A}$ a set of perceptual attributes. Several participants rate every object $o \in \mathcal{O}$ on each attribute $a \in \mathcal{A}$, using an ordinal scale with a fixed number of levels. Writing the image as $\mathbf{I}_o$ and the haptic signals as $\mathbf{S}_o$, the model $f$ predicts one rating per attribute in one pass, $\hat{\mathbf{y}}_o = f(\mathbf{I}_o, \mathbf{S}_o)$.
% JP: 物体に対する人間の触覚属性評価を予測するモデルを構築する。このモデルは、物体の画像と、その物体への接触時に記録された触覚信号を入力とする。$\mathcal{O}$ を物体の集合、$\mathcal{A}$ を知覚属性の集合とする。各物体 $o \in \mathcal{O}$ は、各属性 $a \in \mathcal{A}$ について、複数の参加者によって、段階数が固定された順序尺度で評価される。画像を $\mathbf{I}_o$、触覚信号を $\mathbf{S}_o$ と書くと、モデル $f$ は 1 回の推論で属性ごとに 1 つの評価値を予測する ($\hat{\mathbf{y}}_o = f(\mathbf{I}_o, \mathbf{S}_o)$)。

\subsection{Model Architecture}
\methodname\ consists of two components (\autoref{fig:architecture}): a haptic tokenizer and a base VLM. The haptic tokenizer combines a frozen time-series encoder with a projector and turns the haptic signals into haptic tokens. We use this term for the soft tokens that the haptic tokenizer places in the input space of the base VLM. The base VLM reads these haptic tokens together with the image and text tokens as one sequence and generates the answer.
% JP: HapCap は haptic tokenizer とベース VLM の 2 つの要素から構成される (\autoref{fig:architecture})。haptic tokenizer は凍結した時系列エンコーダと projector からなり、触覚信号を haptic token へと変換する。本論文では、haptic tokenizer がベース VLM の入力空間に置く soft token をこの名で呼ぶ。ベース VLM は、この haptic token を画像トークンおよびテキストトークンとともに 1 つの系列として読み、回答を生成する。

\subsubsection{Haptic tokenizer}
Within the haptic tokenizer, the encoder stays frozen and only the projector is trained. Keeping the encoder frozen preserves its pretrained representation and keeps the number of trained parameters small when few ratings are available.
% JP: haptic tokenizer の中では、エンコーダを凍結し、projector のみを学習する。エンコーダを凍結しておくことで、事前学習で得た表現をそのまま保ち、評価データが少ない状況でも、学習するパラメータ数を小さく抑えられる。

The haptic signals $\mathbf{S}_o$ span several sensor channels recorded while a sensor touches the object. The encoder treats them as a multi-channel time series and turns each recording into a short sequence of fixed-size embeddings. As the encoder we use a time-series foundation model. Models of this kind are pretrained on large collections of time series and can extract informative features from new time series without further training~\cite{MOMENT,mantisv2}. We rely on this property for haptic signals, for which data is scarce.
% JP: 触覚信号 $\mathbf{S}_o$ は、センサが物体に触れている間に記録された複数のセンサチャネルからなる。エンコーダはこれを多チャネル時系列として扱い、各記録を固定長の埋め込みからなる短い列へ変換する。エンコーダには時系列基盤モデルを用いる。この種のモデルは大規模な時系列の集合で事前学習されており、新しい時系列からも追加の学習なしに有用な特徴を抽出できる。本手法では、データの絶対量が少ない触覚信号に対して、この性質を利用する。

The projector, a small multilayer perceptron, maps the haptic information extracted by the encoder into the input space of the VLM. It converts each embedding into one haptic token whose size matches the hidden size of the VLM. Sec.~\ref{sec:implementation} gives the specific encoder, projector, and VLM used in our experiments.
% JP: projector は小さな多層パーセプトロンであり、エンコーダが抽出した触覚情報を VLM の入力空間へ写す。各埋め込みは、VLM の隠れ層と同じ次元をもつ 1 個の haptic token に変換される。実験で用いた具体的なエンコーダ・projector・VLM は Sec.~\ref{sec:implementation} に示す。

\subsubsection{Prompt format}
\label{sec:prompt_format}
We give each example to the base VLM as a chat of two turns from the system and the user. The system turn casts the model as a haptic perception expert. It also states that the haptic signals arrive as haptic tokens rather than as text. The user turn holds the image, the haptic tokens, and an instruction. The instruction asks for an integer rating on every attribute in $\mathcal{A}$. It also specifies the answer format: a JSON object that pairs each attribute with an integer score and a short rationale. Following the image placeholders of the base VLM, we add one special token to the text tokenizer and repeat it once per haptic token. These tokens form the \texttt{<haptic token>} slot in \autoref{fig:architecture}. After the VLM converts the prompt into a sequence of embeddings, we replace the embeddings at these placeholder positions with the haptic tokens.
% JP: 各事例は、system と user の 2 つのターンからなる対話としてベース VLM に与える。system ターンでは、モデルを触覚知覚の専門家として位置づける。あわせて、触覚信号がテキストではなく haptic token として与えられることを明示する。user ターンには、画像、haptic token、指示を置く。指示では $\mathcal{A}$ の各属性について整数の評価値を求める。また、回答の形式として、各属性に整数のスコアと短い根拠を対応づけた JSON オブジェクトを指定する。ベース VLM の画像プレースホルダにならい、特別なトークンを 1 種類だけテキストトークナイザに追加して、haptic token の個数と同じ回数だけ繰り返す。これが図2の \texttt{<haptic token>} のスロットにあたる。VLM がプロンプトを埋め込みの系列に変換した後、このプレースホルダの位置の埋め込みを haptic token で置き換える。

\subsection{Training}
We train \methodname to correct the existing knowledge of the base VLM about the feel of objects, using a small number of human ratings paired with haptic signals.
% JP: HapCap は、少数の人間の評価値と触覚信号の組を用いて、ベース VLM が既に持つ物体の感触についての知識を補正するように学習する。

\subsubsection{LoRA fine-tuning}
We adapt the base VLM with LoRA~\cite{lora} instead of fine-tuning all of its weights. LoRA keeps the pretrained weights of the base VLM fixed and trains only a small number of parameters added to them. This lets us adapt the base VLM with scarce rating data while keeping its pretrained weights intact. For each pretrained weight matrix $\mathbf{W}_0 \in \mathbb{R}^{d \times k}$, LoRA learns a low-rank update built from two thin matrices $\mathbf{B} \in \mathbb{R}^{d \times r}$ and $\mathbf{A} \in \mathbb{R}^{r \times k}$ with $r \ll \min(d,k)$. The adapted layer computes
\begin{equation}
  \mathbf{h} = \mathbf{W}_0 \mathbf{x} + \frac{\alpha}{r} \mathbf{B} \mathbf{A} \mathbf{x},
  \label{eq:lora}
\end{equation}
where $\mathbf{x}$ and $\mathbf{h}$ are the input and output of the layer, $r$ is the rank of the update, and $\alpha$ is a constant that scales the update. We expect the update $\mathbf{B}\mathbf{A}$ to serve two purposes. One is to interpret the haptic tokens, an input that the base VLM did not see during pretraining. The other is to correct the existing knowledge of the base VLM about the feel of objects.
% JP: ベース VLM は、全重みをファインチューニングする代わりに LoRA で適応する。LoRA は、ベース VLM の事前学習済みの重みを固定したまま、そこに追加した少数のパラメータのみを学習する。これにより、事前学習済みの重みを変えずに、少ない評価データでベース VLM を適応できる。LoRA は、事前学習済みの各重み行列 $\mathbf{W}_0 \in \mathbb{R}^{d \times k}$ に対して、$r \ll \min(d,k)$ を満たす 2 つの細い行列 $\mathbf{B} \in \mathbb{R}^{d \times r}$ と $\mathbf{A} \in \mathbb{R}^{r \times k}$ からなる低ランクの更新を学習する。適応後の層は式 (\ref{eq:lora}) を計算する。ここで $\mathbf{x}$ と $\mathbf{h}$ は層の入力と出力、$r$ は更新のランク、$\alpha$ は更新の大きさを調整する定数である。更新 $\mathbf{B}\mathbf{A}$ には 2 つの役割を期待している。1 つは、事前学習では見ていない入力である haptic token を解釈することである。もう 1 つは、物体の感触についてベース VLM が既に持つ知識を補正することである。

\subsubsection{Score-only loss}
Fine-tuning a VLM usually applies the cross-entropy loss to every token of the target answer. To direct the correction to the ratings alone, we instead introduce a score-only loss that applies this loss only to the rating digits. Let $u_1, \dots, u_T$ be the tokens of the target answer and let $c$ be the input, that is, the image tokens, the haptic tokens, and the instruction. The loss is
\begin{equation}
  \mathcal{L} = - \sum_{t=1}^{T} m_t \log p_\theta \! \left( u_t \mid u_{<t}, c \right),
  \label{eq:loss}
\end{equation}
where $\theta$ denotes the trainable parameters, $u_{<t}$ denotes the tokens before $u_t$, and $m_t = 1$ if $u_t$ is a rating digit and $m_t = 0$ otherwise. The JSON format and the rationales therefore receive no loss, and the model generates them with the ability that the base VLM already has.
% JP: VLM のファインチューニングでは通常、目標回答のすべてのトークンに交差エントロピー損失をかける。本手法では、補正を評価値だけに向けるため、代わりに評価値の数字のみにこの損失をかける score-only loss を導入する。$u_1, \dots, u_T$ を目標回答のトークン、$c$ を入力、すなわち画像トークン・haptic token・指示とすると、損失は式 (\ref{eq:loss}) で与えられる。ここで $\theta$ は学習するパラメータ、$u_{<t}$ は $u_t$ より前のトークンを表し、$m_t$ は $u_t$ が評価値の数字であれば 1、それ以外では 0 をとる。したがって JSON の形式や根拠には損失をかけず、モデルはベース VLM が既にもつ能力でそれらを生成する。

\subsubsection{Training procedure}
To introduce the haptic tokenizer into the base VLM, we adopt the two-stage training of LLaVA~\cite{llava}, which introduced a vision encoder into an LLM in the same way. Both stages minimize the score-only loss. The first stage trains only the projector of the haptic tokenizer, which first learns to convert the haptic information extracted by the encoder into a form that the base VLM can read. The second stage adds the LoRA adapters and trains them together with the projector. The adapters can then correct the base VLM's own knowledge starting from haptic tokens that already carry information about the haptic signals, while the projector keeps adjusting to the base VLM as the correction changes it.
% JP: haptic tokenizer をベース VLM に導入するため、同じ方法で視覚エンコーダを LLM に導入した LLaVA の 2 段階の学習を採用する。いずれの段階でも score-only loss を最小化する。第 1 段階では、haptic tokenizer の projector のみを学習し、エンコーダが抽出した触覚情報をベース VLM が読める形へ変換することを、projector にまず学ばせる。第 2 段階では LoRA アダプタを加え、projector とともに学習する。これによりアダプタは、触覚信号の情報を既にもつ haptic token を起点としてベース VLM の知識そのものを補正でき、projector は補正によって変化するベース VLM に合わせて調整を続ける。

\section{EXPERIMENTS}
\label{sec:experiment}

We ran all experiments on a public dataset that pairs the photographs and haptic signals of objects with human ratings. In each experiment, we measured how closely the estimated ratings agreed with the human ratings. Sec.~\ref{sec:discussion} answers the following three questions from these results.
\begin{itemize}
  \item[\textbf{Q1}] Can a pretrained VLM corrected with a few human ratings estimate them more accurately than prior estimators, even with less training data?
  \item[\textbf{Q2}] On which adjectives, and in what way, does fine-tuning correct the knowledge of the base VLM?
  \item[\textbf{Q3}] Do the choice and size of the base VLM change how closely the estimates agree with human ratings?
\end{itemize}
% JP: すべての実験は、物体の写真と触覚信号を人間の評価値に対応づけた公開データセットで行った。各実験では、推定した評価値が人間の評価値とどれだけ一致するかを測った。これらの結果から、Sec.~\ref{sec:discussion} で以下の 3 つの問いに答える。
% Q1: 少数の人間の評価値で補正した事前学習済み VLM は、学習データが少なくても、既存の推定器より正確に人間の評価値を推定できるか。
% Q2: fine-tune は、ベース VLM の知識を、どの形容詞について、どのように補正するか。
% Q3: ベース VLM の選択とサイズによって、推定と人間の評価値との一致の度合いは変わるか。

\subsection{Setup}
\subsubsection{Dataset}
% dataset
We used the Penn Haptic Adjective Corpus 2 (PHAC-2)~\cite{chu2015phac2} and collected no new data. For each of $60$ everyday objects, PHAC-2 provides haptic signals recorded by a tactile sensor and a photograph taken from a different angle in each trial, together with human ratings on ten haptic adjectives. Each object was rated by $12$ participants, who differed from object to object and gave the ratings on a 1--5 scale after touching the object themselves. These adjectives form the attribute set $\mathcal{A}$: cold, hard, moldable, rough, slippery, smooth, soft, springy, sticky, and warm. However, some objects lack a photograph or ratings. We therefore used the $52$ objects that have both, which gave $520$ object--attribute cells. We manually cropped each photograph so that the object filled the frame, and gave all models the same images at a resolution of $1024 \times 680$ pixels.
% JP: Penn Haptic Adjective Corpus 2 (PHAC-2) を用い、新たなデータは収集していない。PHAC-2 は日用品 60 物体のそれぞれについて、触覚センサで記録した触覚信号と、試行ごとに異なる角度から撮影した写真、および 10 個の触覚形容詞に対する人間の評価値を提供する。各物体は 12 名の参加者によって評価されており、参加者の顔ぶれは物体ごとに異なる。参加者は物体に実際に触れたうえで 1--5 尺度で評価値を与えた。これらの形容詞が属性集合 $\mathcal{A}$ をなす：cold, hard, moldable, rough, slippery, smooth, soft, springy, sticky, warm。ただし、写真または評価値が欠けている物体もある。そこで、両方がそろう 52 物体を用い、520 個の物体-属性セルを得た。各写真は物体が画像いっぱいに写るよう人手でクロップし、すべてのモデルに解像度 $1024 \times 680$ ピクセルの同じ画像を与えた。

% haptic signals
The haptic signals come from two BioTac fingertip sensors~\cite{wettels2008biotac}, one on each finger of a robot gripper. PHAC-2 records ten trials per object, and we used the eight trials for which both the haptic signals and an image of the object were available. In each trial, the gripper performs four exploratory procedures on the object: a squeeze, a hold, a slow slide, and a fast slide.
% JP: 触覚信号は、ロボットグリッパの両指に 1 個ずつ取り付けた 2 個の BioTac 指先センサから得られる。PHAC-2 は物体ごとに 10 試行を記録しており、そのうち触覚信号と物体の画像がそろう 8 試行を用いた。各試行でグリッパは物体に対して squeeze、hold、slow slide、fast slide の 4 つの探索行動を行う。

\subsubsection{Training and evaluation protocol}
We paired the haptic signals of each trial with the photograph taken in the same trial to form one example, which gave $416$ examples. Each time an example was used in training, we drew one of the $12$ participants who rated the object at random and used that participant's ratings on all ten adjectives as the target. Note that we did not train the rationales, for which PHAC-2 provides no data, and therefore left the rationale field of every attribute empty in the target. To test generalization to objects not used in training, we used five-fold cross-validation over objects. For every method, we held out $20\%$ of the training objects of each fold for early stopping, and we report the mean $\pm$ standard deviation over five training seeds. At evaluation, the model rated each of the eight trials of a held-out object on every attribute with an integer score, which gave eight scores per object--attribute cell.
% JP: 各試行の触覚信号を同じ試行で撮影した写真と対にして 1 つの事例とし、416 個の事例を得た。学習で各事例を用いるたびに、その物体を評価した 12 名の中から 1 名を無作為に選び、その参加者の 10 個の形容詞すべてに対する評価値を目標値とした。なお、根拠については学習しないため（PHAC-2 には根拠のデータがない）、目標回答ではすべての属性の根拠の欄を空とした。学習に使っていない物体に対する汎化性を確かめるため、物体単位の 5-fold 交差検証を用いた。すべての手法で、各 fold の学習物体の 20% を early stopping のために取り分け、5 つの学習 seed での平均 ± 標準偏差を示す。評価時には、テスト対象の物体の 8 試行それぞれについて、モデルが各属性を整数で評価し、物体-属性セルごとに 8 個のスコアを得た。

\subsubsection{Metrics}
\begin{itemize}
  \item \textbf{Mean absolute error (MAE)} measures agreement with the average human rating. For each cell, we took the absolute difference between the mean of the eight trial scores and the mean human rating, and averaged it over the $520$ cells.
  % JP: 平均絶対誤差（MAE）は、人間の平均的な評価との一致を測る。各セルについて、8 試行のスコアの平均と人間の評価値の平均との差の絶対値をとり、520 セルで平均した。
  \item \textbf{Spearman rank correlation ($\rho$)} measures whether a model orders the objects as people do. For each attribute and trial, we ranked the $52$ objects by the model scores and by the mean human ratings. $\rho$ was the Pearson correlation between the two rankings, and we averaged it over the eight trials and ten attributes.
  % JP: Spearman の順位相関（$\rho$）は、モデルが物体を人と同じ順に並べるかを測る。各属性・各試行について、52 物体をモデルのスコアと人間の平均評価値でそれぞれ順位付けた。$\rho$ はその 2 つの順位の Pearson 相関であり、これを 8 試行と 10 属性で平均した。
  \item \textbf{Wasserstein distance ($W_1$)} measures how closely the empirical distribution of the trial scores matches that of the individual human ratings. For each cell, we treated the eight trial scores and the individual human ratings as two distributions. $W_1$ is in units of the rating scale, and we averaged it over the $520$ cells.
  % JP: Wasserstein 距離（$W_1$）は、試行スコアの経験分布が人間の個別の評価値の経験分布にどれだけ近いかを測る。各セルについて、8 試行のスコアと人間の個別の評価値を、2 つの分布とみなした。$W_1$ は評価尺度の単位をもち、520 セルで平均した。
  \item \textbf{Equivalence count (Equiv./520)} counts, among the $520$ cells, those in which the model rating is statistically equivalent to the human ratings. For each cell, we tested whether the individual human ratings were centered within $\pm\delta$ of the mean trial score. The test was a two one-sided test (TOST) with Wilcoxon signed-rank tests at a significance level of $0.05$. The margin $\delta$ was half the across-object standard deviation of the mean human ratings on each attribute.
  % JP: 同等セル数（Equiv./520）は、520 セルのうち、モデルの評価値が人間の評価値と統計的に同等とみなせるセルの数を数える。各セルについて、人間の個別の評価値の中心が試行スコアの平均から $\pm\delta$ 以内にあるかを、Wilcoxon の符号順位検定による有意水準 0.05 の two one-sided test (TOST) で判定した。マージン $\delta$ は、属性ごとに人間の平均評価値の物体間標準偏差の半分とした。
\end{itemize}

\subsubsection{Compared methods}
We compared the three prior estimators described in Sec.~\ref{subsec:estimation}: \textbf{Visual CNN}~\cite{hassan2023_Haptic_CNN}, which takes the image, and \textbf{Visual-Haptic CNN}~\cite{Gao2016_visual-haptic_CNN} and \textbf{Visuo-Tactile Net}~\cite{Awan2025_visuo-tactile_network}, which take the image and the haptic signals.
All three methods extract the image features with a ResNet-50~\cite{he2016resnet} pretrained on ImageNet~\cite{deng2009imagenet}, and this extractor is their only pretrained part. We trained each of them on PHAC-2 under the same splits and with the same targets as ours, the ratings of one participant drawn at random. Because the participants answered with integers, we also rounded their trial scores to integers from 1 to 5, as our model outputs, before computing the metrics.
% JP: Sec.~\ref{subsec:estimation} で述べた 3 つの既存の推定器と比較した。画像を入力とする Visual CNN と、画像と触覚信号を入力とする Visual-Haptic CNN および Visuo-Tactile Net である。3 つの手法はいずれも、ImageNet で事前学習した ResNet-50 で画像特徴を抽出しており、事前学習されているのはこの抽出器だけである。各手法は、本手法と同じ分割と同じ目標値（無作為に選んだ 1 名の評価値）のもとで PHAC-2 上で学習した。参加者は整数で回答するため、試行ごとのスコアも本手法の出力と同じく 1 から 5 の整数に丸めてから指標を計算した。

We also ran an image-only variant of \methodname, which shared the base VLM and the LoRA settings but had no haptic tokenizer. We therefore trained it with LoRA alone in a single stage.
% JP: また、HapCap の画像のみの変種も実行した。この変種はベース VLM と LoRA の設定を共有するが、haptic tokenizer をもたない。そのため、LoRA のみを 1 段階で学習した。

\subsubsection{Implementation details}
\label{sec:implementation}
We used Qwen3-VL-8B~\cite{qwen3vl} as the VLM and MantisV2~\cite{mantisv2} as the time-series foundation model. We used a two-layer MLP with a hidden size of $1024$ as the projector. We attached the LoRA adapters to the query, key, value, and output projections of the language model with a rank of $r = 32$, and scaled their update by $\alpha / r$ with $\alpha = 64$.
% JP: VLM には Qwen3-VL-8B を、時系列基盤モデルには MantisV2 を用いた。projector には隠れ層の次元が 1024 の 2 層 MLP を用いた。LoRA アダプタはランク $r = 32$ で言語モデルの query, key, value, output の射影に付与し、その更新には $\alpha = 64$ としてスケーリング係数 $\alpha / r$ をかけた。

We preprocessed the haptic signals as in the implementation of Visual-Haptic CNN~\cite{Gao2016_visual-haptic_CNN} before feeding them to the model. From each of the four phases, which PHAC-2 labels in every recording, we took $512$ equally spaced points, the input length of MantisV2. From each finger, we took ten channels per phase: the static pressure, the vibration, the temperature, the heat flow, the first four principal components of the signals of the $19$ electrodes, the gripper effort, and the norm of the wrist acceleration. The last two are shared by both fingers. For each exploratory procedure, we fitted the principal component analysis to the electrode signals of both fingers in all $416$ examples, including the test objects but using no ratings. MantisV2 embeds one channel at a time, which gives $20$ embeddings per phase; we concatenated them into one embedding. The projector mapped the four embeddings to four haptic tokens.
% JP: 触覚信号は Visual-Haptic CNN~\cite{Gao2016_visual-haptic_CNN} の実装にならって前処理し、モデルへ入力した。PHAC-2 が各記録でラベル付けしている 4 つのフェーズのそれぞれから、MantisV2 の入力長である 512 点を等間隔に取り出した。各指からはフェーズごとに 10 チャネルを用いた。静圧、振動、温度、熱流、19 個の電極の信号の第 1〜4 主成分、把持力、手首加速度のノルムである。最後の 2 つは両指で共通である。探索行動ごとに、テスト物体を含む全 416 事例の両指の電極信号に主成分分析を当てはめた。この当てはめに評価値は用いていない。MantisV2 は 1 チャネルずつ埋め込むので、1 つのフェーズにつき 20 個の埋め込みが得られる。これらを連結して 1 つの埋め込みとした。projector は 4 つの埋め込みを 4 つの haptic token に写像した。

We trained with AdamW at a learning rate of $10^{-4}$ and a batch size of $8$ on a single NVIDIA RTX 5090 GPU. Each of the two stages ran for $2$ epochs. At evaluation, the model decoded greedily, which returns the same answer for the same input; we therefore report a single run for the zero-shot setting.
% JP: 最適化には AdamW を用い、学習率は $10^{-4}$、バッチサイズは 8 とし、NVIDIA RTX 5090 GPU 1 枚で学習した。2 つの段階はいずれも 2 エポック学習した。評価時には greedy デコーディングで生成した。greedy デコーディングは同じ入力に対して常に同じ回答を返すため、zero-shot については 1 回分の結果をそのまま示す。

\subsection{Comparison With Prior Estimation Methods (Q1)}
\label{sec:comparison}

% 【概要】1. 提案手法は既存の（ほぼ）スクラッチ学習のどのモデルよりも全ての指標で強い
Table~\ref{tab:exp1} compares \methodname with the prior estimators. \methodname outperformed all prior estimators on all four metrics. Against Visual-Haptic CNN, the best of them in three of the four metrics, it lowered the MAE by $6.9\%$ ($0.45$ to $0.42$).
% JP: Table~\ref{tab:exp1} に HapCap と既存の推定手法の比較を示す。HapCap は 4 つの指標すべてで、どの既存の推定器も上回った。4 つの指標のうち 3 つで既存の推定器の最良である Visual-Haptic CNN に対しては、MAE を 6.9% 下げた (0.45 から 0.42)。

% 2. imageだけの比較でもHapcapが強い＆一部のimage+hapticsのモデルよりHapcap（image only）のほうが強かったりする
\methodname (image only) also outperformed all prior estimators on all four metrics, including those that receive the haptic signals.
% JP: HapCap (画像のみ) も、触覚信号を入力とするものを含め、すべての既存の推定器を 4 つの指標すべてで上回った。
% 3. 触覚を入れても 4 指標では大きな改善はない（詳細は Sec. IV-D）
Adding the haptic signals did not substantially improve \methodname over the image-only variant on any of the four metrics. Sec.~\ref{sec:per_attribute} analyzes this point in more detail.
% JP: 触覚信号を加えても、4 つの指標のいずれでも、HapCap は画像のみの変種から大きくは改善しなかった。この点については Sec.~\ref{sec:per_attribute} でより詳しく解析する。

\begin{table}[t]
\centering
\caption{Agreement with human ratings on PHAC-2.}
\label{tab:exp1}
\footnotesize
\setlength{\tabcolsep}{2pt}
\resizebox{\linewidth}{!}{%
\begin{tabular}{@{}llcccc@{}}
\toprule
Modality & Method & MAE $\downarrow$ & $\rho$ $\uparrow$ & $W_1$ $\downarrow$ & Equiv./520 $\uparrow$ \\
\midrule
\multirow{2}{*}{Image}
  & Visual CNN~\cite{hassan2023_Haptic_CNN}    & 0.53$\pm$0.01 & 0.46$\pm$0.02 & 0.63$\pm$0.01 & 149.6$\pm$4.8 \\
  % (3 桁版) & Visual CNN~\cite{hassan2023_Haptic_CNN}    & 0.526{\tiny$\pm$0.014} & 0.463{\tiny$\pm$0.023} & 0.630{\tiny$\pm$0.010} & 149.6{\tiny$\pm$4.8} \\
  & \methodname{} (image only)  & 0.43$\pm$0.01 & \textbf{0.62}$\pm$0.01 & 0.53$\pm$0.01 & 192.6$\pm$2.3 \\
  % (3 桁版) & \methodname{} (image only)  & 0.431{\tiny$\pm$0.011} & \textbf{0.621}{\tiny$\pm$0.012} & 0.528{\tiny$\pm$0.007} & 192.6{\tiny$\pm$2.3} \\
\midrule
\multirow{3}{*}{\shortstack[l]{Image +\\haptics}}
  & Visual-Haptic CNN~\cite{Gao2016_visual-haptic_CNN}          & 0.45$\pm$0.01 & 0.52$\pm$0.01 & 0.56$\pm$0.01 & 176.4$\pm$3.6 \\
  % (3 桁版) & Visual-Haptic CNN~\cite{Gao2016_visual-haptic_CNN}          & 0.450{\tiny$\pm$0.011} & 0.515{\tiny$\pm$0.014} & 0.563{\tiny$\pm$0.009} & 176.4{\tiny$\pm$3.6} \\
  & Visuo-Tactile Net~\cite{Awan2025_visuo-tactile_network}        & 0.49$\pm$0.01 & 0.54$\pm$0.02 & 0.60$\pm$0.01 & 160.8$\pm$5.3 \\
  % (3 桁版) & Visuo-Tactile Net~\cite{Awan2025_visuo-tactile_network}        & 0.486{\tiny$\pm$0.009} & 0.542{\tiny$\pm$0.020} & 0.602{\tiny$\pm$0.014} & 160.8{\tiny$\pm$5.3} \\
  & \methodname{} & \textbf{0.42}$\pm$0.01 & 0.61$\pm$0.01 & \textbf{0.52}$\pm$0.01 & \textbf{193.8}$\pm$5.5 \\
  % (3 桁版) & \methodname{} & \textbf{0.419}{\tiny$\pm$0.010} & 0.612{\tiny$\pm$0.010} & \textbf{0.517}{\tiny$\pm$0.007} & \textbf{193.8}{\tiny$\pm$5.5} \\
% \midrule
% \multicolumn{2}{@{}l}{Human} & 0.524 & 0.673 & 0.381 & 192 \\  % 人間（各参加者 vs 残り、10 軸平均、Equiv. は /520 換算）。評価条件が他の行と異なる
\bottomrule
\end{tabular}
}
\end{table}
% JP: 表Iキャプション: PHAC-2 における人間評価との一致度。
\begin{table}[t]
  \centering
  \caption{Comparison across base VLMs.}
  \label{tab:exp3}
  \footnotesize
  \setlength{\tabcolsep}{2pt}
  \resizebox{\linewidth}{!}{%
  \begin{tabular}{@{}llcccc@{}}
  \toprule
  Setting & Base VLM & MAE $\downarrow$ & $\rho$ $\uparrow$ & $W_1$ $\downarrow$ & Equiv./520 $\uparrow$ \\
  \midrule
  \multirow{3}{*}{\shortstack[l]{Zero-shot\\(image)}}
    & Qwen3-VL-8B    & \textbf{0.68} & 0.47 & \textbf{0.75} & 136 \\
    % (3 桁版) & Qwen3-VL-8B    & \textbf{0.683} & 0.471 & \textbf{0.750} & 136 \\
    % & Qwen3.5-9B & 0.579 & 0.563 & 0.668 & 154 \\  % Qwen3-VL 系に絞るため除外
    & Gemma-4-12B & 0.70 & \textbf{0.65} & 0.77 & 142 \\
    % (3 桁版) & Gemma-4-12B & 0.703 & \textbf{0.651} & 0.774 & 142 \\
    & Llama-3.2-Vision-11B & 0.74 & 0.20 & 0.78 & \textbf{171} \\
    % (3 桁版) & Llama-3.2-Vision-11B & 0.739 & 0.201 & 0.775 & \textbf{171} \\
  \midrule
  \multirow{3}{*}{\shortstack[l]{Fine-tuned\\(image +\\haptics)}}
    & Qwen3-VL-8B  & \textbf{0.42}$\pm$0.01 & 0.61$\pm$0.01 & \textbf{0.52}$\pm$0.01 & \textbf{193.8}$\pm$5.5 \\
    % (3 桁版) & Qwen3-VL-8B  & \textbf{0.419}{\tiny$\pm$0.010} & 0.612{\tiny$\pm$0.010} & \textbf{0.517}{\tiny$\pm$0.007} & \textbf{193.8}{\tiny$\pm$5.5} \\
    % & Qwen3.5-9B & 0.419 & 0.639 & 0.535 & 195 \\  % Qwen3-VL 系に絞るため除外
    & Gemma-4-12B & 0.43$\pm$0.03 & \textbf{0.65}$\pm$0.01 & 0.54$\pm$0.02 & 192.0$\pm$3.6 \\
    % (3 桁版) & Gemma-4-12B & 0.433{\tiny$\pm$0.026} & \textbf{0.647}{\tiny$\pm$0.014} & 0.543{\tiny$\pm$0.023} & 192.0{\tiny$\pm$3.6} \\
    & Llama-3.2-Vision-11B & 0.44$\pm$0.02 & 0.55$\pm$0.02 & 0.53$\pm$0.01 & 181.3$\pm$5.0 \\
    % (3 桁版) & Llama-3.2-Vision-11B & 0.440{\tiny$\pm$0.015} & 0.550{\tiny$\pm$0.018} & 0.530{\tiny$\pm$0.012} & 181.3{\tiny$\pm$5.0} \\
  \bottomrule
\end{tabular}
}
  
\end{table}
% JP: 表キャプション: ベース VLM 間の比較。

% 学習データの少なさに対してVLMは既存のフルスクラッチ学習モデルより効率的に性能を上げられるのか？
\subsection{Performance Across Amounts of Training Data (Q1)}
\label{sec:data_efficiency}
We reduced the training objects of each fold from all $41$--$42$ objects, as used in Sec.~\ref{sec:comparison} ($100\%$), to $50\%$ and $25\%$ ($33$--$34$, $17$, and $8$--$9$ objects after holding out $20\%$ for validation). We drew each subset five times in proportion to the material categories, and all methods were trained on the same draws and tested on the same objects. For all methods, we increased the number of epochs to keep the training steps equal to those at $100\%$.
% JP: 各 fold の学習物体を、Sec.~\ref{sec:comparison} で用いた 41〜42 個すべて（100%）から、50% と 25% に減らした（validation に 20% を取り分けた後はそれぞれ 33〜34 個、17 個、8〜9 個）。各部分集合は素材カテゴリの比率に合わせて 5 回抽出し、すべての手法を同じ抽出結果で学習し、同じ物体でテストした。すべての手法について、学習ステップ数が 100% のときとそろうよう epoch 数を増やした。

\begin{figure*}[t]
    \centering
    \includegraphics[width=\linewidth]{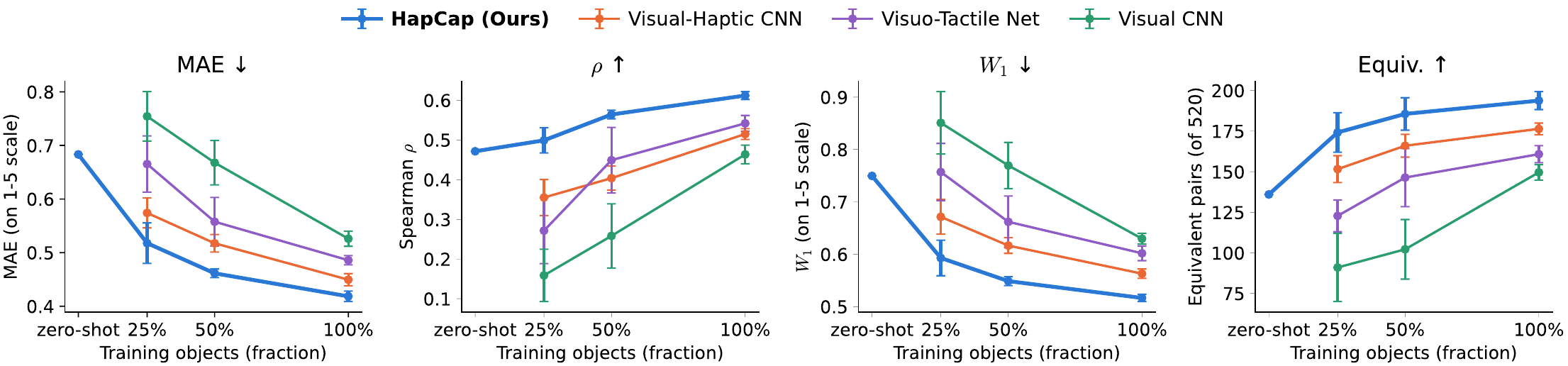}
    \caption{Agreement with human ratings against the fraction of training data. \methodname outperformed all prior estimators on all four metrics at every fraction. The zero-shot point is Qwen3-VL-8B without fine-tuning, given only the image. Error bars show the standard deviation over five training seeds.}
    \label{fig:data_efficiency}
\end{figure*}

% データ量を減らしたときの各手法の性能の落ち方の比較
% 少ないデータ量での HapCap と既存手法の比較
As shown in \autoref{fig:data_efficiency}, \methodname outperformed all prior estimators on all four metrics at every fraction of the training data. When the training data was reduced, the prior estimators lost more performance than \methodname did. With half of the training data, \methodname outperformed Visual-Haptic CNN trained on all of it in $\rho$, $W_1$, and the number of equivalent cells. In MAE, it came close to that model ($0.46$ vs.\ $0.45$).
% JP: \autoref{fig:data_efficiency} に示すように、HapCap は、学習データのどの割合でも、4 つの指標すべてで既存の推定器をすべて上回った。学習データを減らしたとき、既存の推定器は HapCap よりも大きく性能を落とした。学習データの半分で、HapCap は、全データで学習した Visual-Haptic CNN を $\rho$、$W_1$、equivalent なセルの数で上回った。MAE でも、このモデルに近かった (0.46 対 0.45)。

% JP: 図キャプション: 学習データの割合に対する、人間評価との一致度。HapCap は、どの割合でも 4 つの指標すべてで既存の推定器をすべて上回った。zero-shot の点は、fine-tune していない Qwen3-VL-8B に画像のみを入力した結果である。エラーバーは 5 つの学習 seed の標準偏差を示す。

\subsection{Effect of Fine-Tuning per Attribute (Q2)}
\label{sec:per_attribute}
\begin{figure*}[t]
    \centering
    \includegraphics[width=0.9\linewidth]{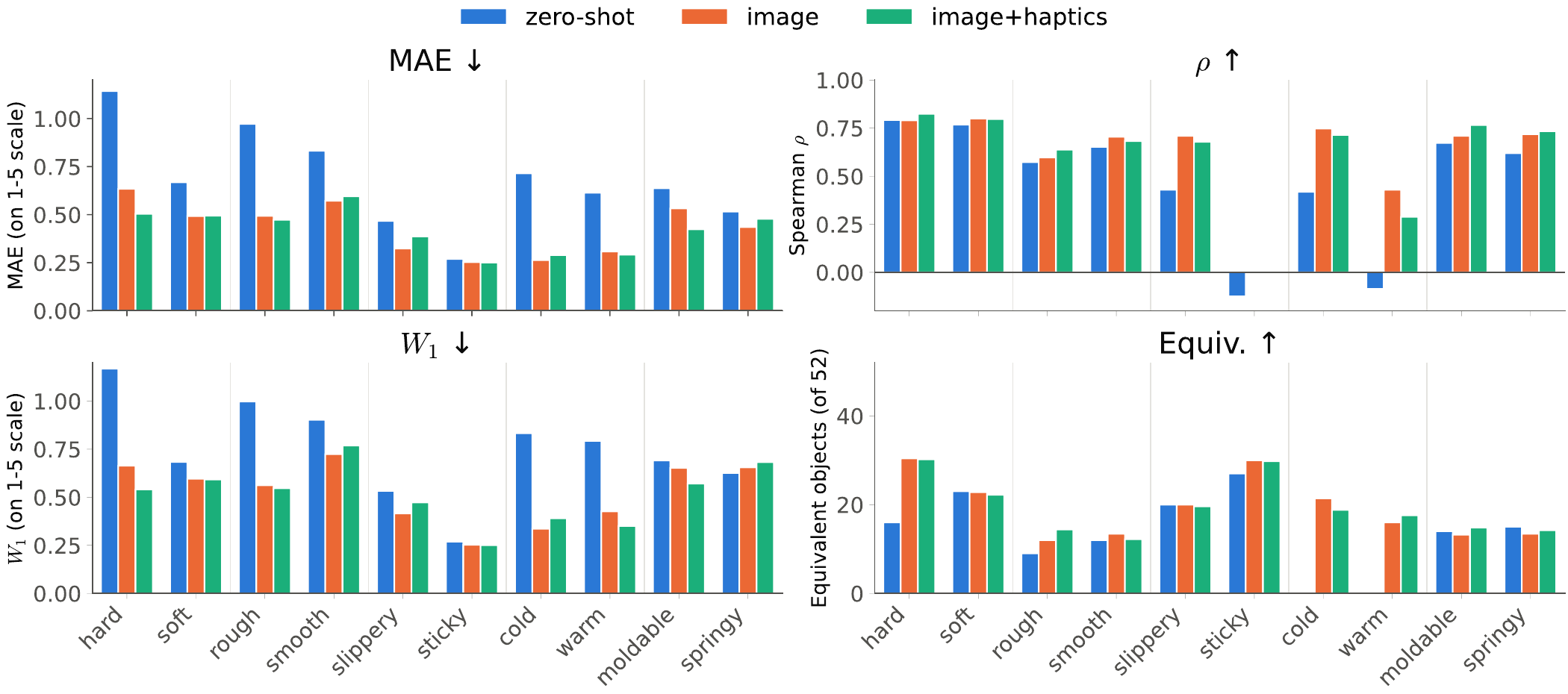}
    \caption{Agreement with human ratings on each attribute for the zero-shot Qwen3-VL-8B, \methodname{} (image only), and \methodname{} (image + haptics).}
    \label{fig:per_attribute}
\end{figure*}

% finetuneはVLMのどの触知覚をどのように改善するのか？
To examine what fine-tuning corrects in the base VLM, \autoref{fig:per_attribute} breaks down the results by attribute for the zero-shot Qwen3-VL-8B, given only the image, and for \methodname with and without the haptic signals.
% JP: fine-tune がベース VLM の何を補正するかを調べるため、\autoref{fig:per_attribute} に、画像のみを入力した zero-shot の Qwen3-VL-8B と、触覚信号あり・なしの \methodname について、結果を属性ごとに分けて示す。

% fine-tuneで最も改善した軸は温冷感
Fine-tuning improved the agreement most on the thermal attributes, cold and warm. In the zero-shot setting, none of the $52$ cells was equivalent on either attribute, and the estimates for warm did not follow the human ranking ($\rho = -0.09$). After fine-tuning with the image alone, the number of equivalent cells rose to $21.4$ for cold and $16.0$ for warm. The value of $\rho$ improved from $0.42$ to $0.75$ for cold and from $-0.09$ to $0.43$ for warm. On sticky, almost all participants rated every object as $1$; the MAE was therefore low, whereas $\rho$, which depends on differences between objects, stayed near zero.
% JP: fine-tune によって一致度が最も改善したのは、温冷の属性である cold と warm であった。zero-shot では、どちらの属性でも 52 セルのうち equivalent なセルは 1 つもなく、warm の推定は人間の順位付けに沿っていなかった ($\rho = -0.09$)。 画像のみで fine-tune すると、equivalent なセルの数は cold で 21.4、warm で 16.0 になった。$\rho$ は、cold で 0.42 から 0.75 に、warm で -0.09 から 0.43 に改善した。sticky では、ほぼすべての参加者がすべての物体に 1 をつけた。そのため MAE は小さかったが、物体間の差に依存する $\rho$ は 0 付近にとどまった。

% zero-shotでの順位関係とfinetune後の順位関係
On hard and rough, the zero-shot estimates already ranked objects similarly to human ratings, but their values deviated from the ratings. On hard, the zero-shot $\rho$ was $0.79$ and remained $0.79$ after fine-tuning. Fine-tuning nevertheless improved the MAE from $1.14$ to $0.63$ and nearly doubled the number of equivalent cells from $16$ to $30.4$. Rough showed the same trend, and its MAE improved from $0.97$ to $0.49$.
% JP: hard と rough では、zero-shot の推定は既に人間の評定と近い順位で物体を並べていたが、その値は評定からずれていた。hard では zero-shot の $\rho$ が 0.79 であり、fine-tune 後も 0.79 のままであった。それでも fine-tune によって、MAE は 1.14 から 0.63 に改善し、equivalent なセルの数は 16 から 30.4 とほぼ倍増した。rough も同じ傾向を示し、MAE は 0.97 から 0.49 に改善した。

% 触覚は画像に対して何の触知覚を改善するのか？
Adding the haptic signals improved the MAE most on hard ($0.63$ to $0.50$) and moldable ($0.53$ to $0.42$). On slippery, springy, cold, and smooth, however, the MAE was higher with the haptic signals than without them (e.g., $0.39$ vs.\ $0.32$ on slippery). On warm, $\rho$ fell from $0.43$ to $0.29$.
% JP: 触覚信号を加えると、MAE は hard (0.63 から 0.50) と moldable (0.53 から 0.42) で最も改善した。ただし slippery、springy、cold、smooth では、触覚信号を加えた方が加えない場合より MAE が大きかった (例：slippery で 0.39 対 0.32)。warm では $\rho$ が 0.43 から 0.29 に下がった。

% JP: 図キャプション: zero-shot の Qwen3-VL-8B、HapCap (画像のみ)、HapCap (画像 + 触覚) について、属性ごとの人間評価との一致度。fine-tune したモデルの値は 5 つの学習 seed の平均である。

\subsection{Effect of the Base VLM and Its Size (Q3)}
\label{sec:backbones}
To examine how the choice of the base VLM affects the estimates, we replaced Qwen3-VL-8B with Gemma-4-12B~\cite{gemma4} (hereafter Gemma) and Llama-3.2-Vision-11B~\cite{llama3} (Llama) (Table~\ref{tab:exp3}).
% JP: ベース VLM の選択が推定にどう影響するかを調べるため、Qwen3-VL-8B を Gemma-4-12B（以下 Gemma）と Llama-3.2-Vision-11B（以下 Llama） に置き換えた (Table~\ref{tab:exp3})。

% VLM間の性能の比較
In the zero-shot setting, each base VLM excelled on different metrics: Qwen3-VL-8B in MAE and $W_1$, Gemma in $\rho$, and Llama in the number of equivalent cells. The number of equivalent cells of Llama was unduly high, because it gave a score of $1$ in most of its ratings. The base VLMs differed little in MAE and $W_1$ but widely in $\rho$ ($0.20$--$0.65$). After fine-tuning, Qwen3-VL-8B was the best in MAE and $W_1$ and on par with Gemma in the number of equivalent cells, whereas Gemma was the best in $\rho$.
% JP: zero-shot では、ベース VLM ごとに優れる指標が異なった。MAE と $W_1$ では Qwen3-VL-8B、$\rho$ では Gemma、equivalent なセルの数では Llama が最も優れていた。ただし、Llama の equivalent なセルの数は、評価値の大半を 1 としていたために不当に高かった。ベース VLM 間の差は MAE と $W_1$ では小さかったが、$\rho$ では大きかった (0.20--0.65)。fine-tune 後は、Qwen3-VL-8B が MAE と $W_1$ で最も優れ、equivalent なセルの数では Gemma と同程度であった。一方、$\rho$ では Gemma が最も優れていた。

\begin{figure*}[t]
    \centering
    \includegraphics[width=\linewidth]{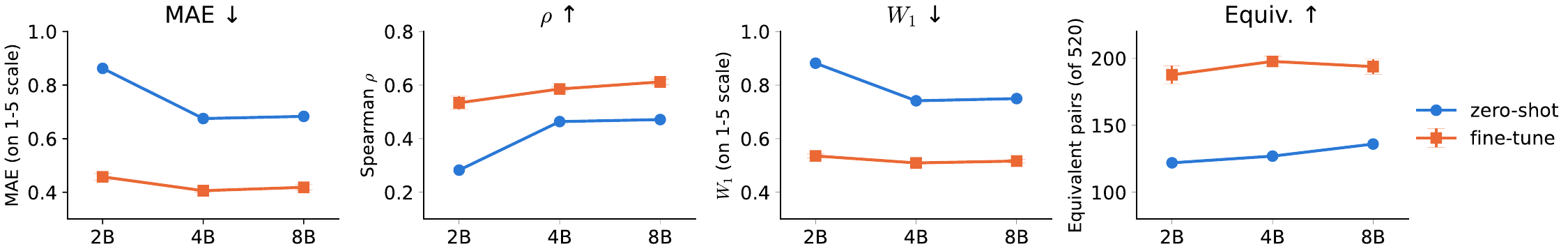}
    \caption{Effect of the model size (Qwen3-VL). Fine-tuned values are the mean and standard deviation over five training seeds.}
    \label{fig:size}
\end{figure*}

% ベースVLMサイズが触知覚に与える影響
We next examined how the size of the base VLM affects the estimates. We compared the 2B, 4B, and 8B models of Qwen3-VL, the best base VLM in most metrics after fine-tuning, zero-shot and after fine-tuning (\autoref{fig:size}). After fine-tuning, $\rho$ improved from 2B to 4B to 8B ($0.53$, $0.59$, and $0.61$), and the 2B model was the worst in MAE and $W_1$. The 4B model was slightly better than the 8B model in MAE, $W_1$, and the number of equivalent cells, within the standard deviations (e.g., MAE $0.41$ vs.\ $0.42$). In the zero-shot setting, MAE, $\rho$, and $W_1$ improved from 2B to 4B but changed little from 4B to 8B (e.g., MAE $0.68$ for both).
% JP: 次に、ベース VLM のサイズが推定にどう影響するかを調べた。fine-tune 後にほとんどの指標で最も優れたベース VLM である Qwen3-VL の 2B、4B、8B のモデルを、zero-shot と fine-tune 後の両方で比較した (\autoref{fig:size})。fine-tune 後は、$\rho$ が 2B から 4B、4B から 8B へと改善し (0.53、0.59、0.61)、MAE と $W_1$ では 2B が最も劣った。MAE、$W_1$、equivalent なセルの数では 4B が 8B よりわずかに良かったが、その差は標準偏差の範囲内であった (例：MAE 0.41 対 0.42)。zero-shot では、MAE、$\rho$、$W_1$ が 2B から 4B にかけて改善したが、4B から 8B ではほとんど変わらなかった (例：MAE はいずれも 0.68)。

% サイズの表は Fig.~\ref{fig:size} と内容が重なるため外した。
% \begin{table}[t]
% \centering
% \caption{Comparison across model sizes of Qwen3-VL.}
% \label{tab:size}
% \setlength{\tabcolsep}{2pt}
% \begin{tabular}{@{}llcccc@{}}
% \toprule
% Setting & Size & MAE $\downarrow$ & $\rho$ $\uparrow$ & $W_1$ $\downarrow$ & Equiv. $\uparrow$ \\
% \midrule
% \multirow{3}{*}{Zero-shot}
%   & 2B & 0.862 & 0.283 & 0.882 & 122 \\
%   & 4B & \textbf{0.675} & 0.464 & \textbf{0.741} & 127 \\
%   & 8B & 0.683 & \textbf{0.471} & 0.750 & \textbf{136} \\
% \midrule
% \multirow{3}{*}{Fine-tuned}
%   & 2B & 0.472 & 0.563 & 0.566 & 182 \\
%   & 4B & 0.409 & 0.596 & 0.513 & 196 \\
%   & 8B & \textbf{0.393} & \textbf{0.652} & \textbf{0.509} & \textbf{204} \\
% \bottomrule
% \end{tabular}
% \end{table}
% JP: 表キャプション: Qwen3-VL のモデルサイズ間の比較。

% JP: 図キャプション: モデルサイズの影響 (Qwen3-VL)。fine-tune 後の値は 5 つの学習 seed の平均と標準偏差である。

\subsection{Qualitative Examples}
\begin{figure}[t]
    \centering
    \includegraphics[width=\linewidth]{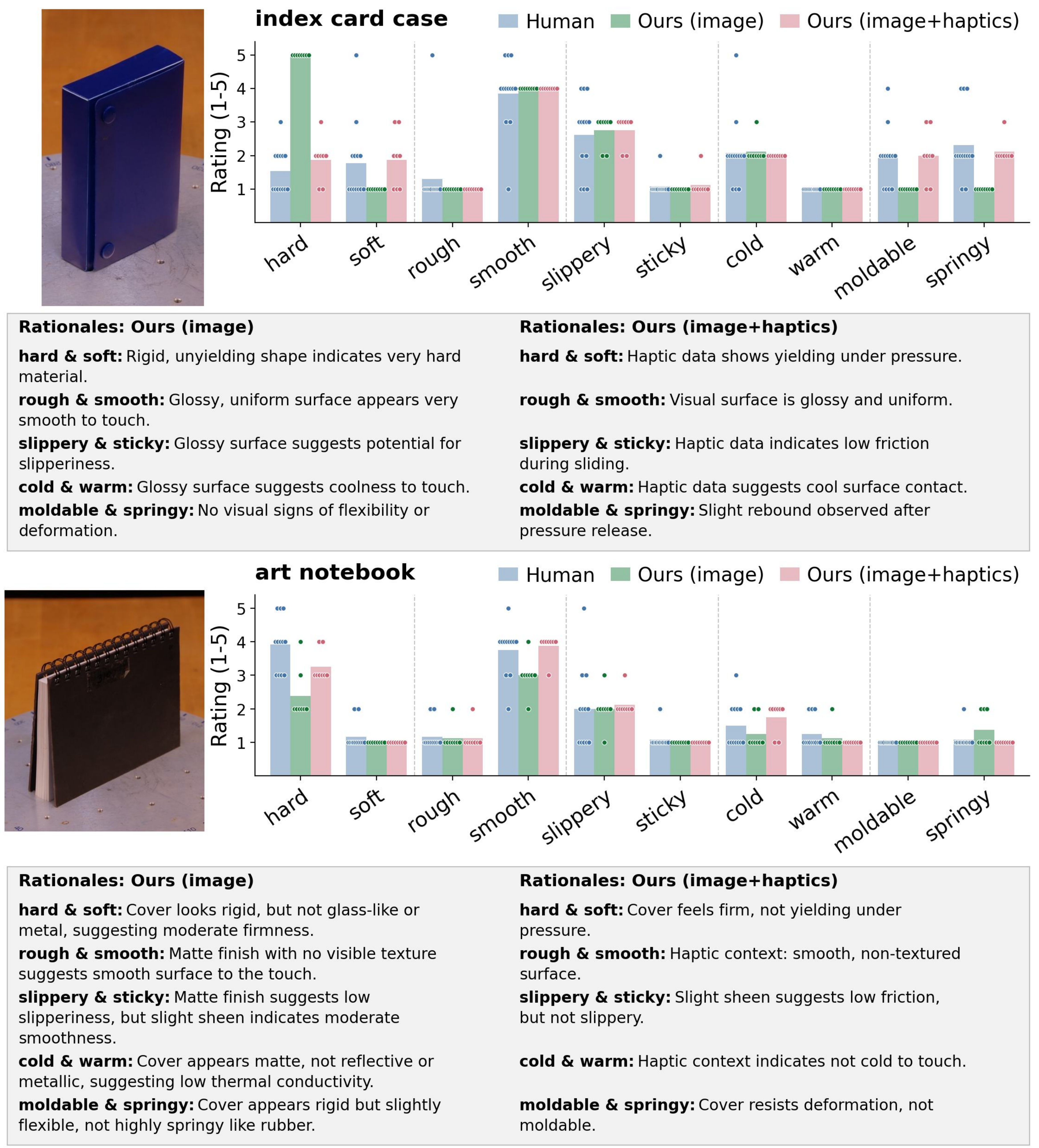}
    \caption{Ratings and rationales of \methodname (image only) and \methodname (image + haptics) for two held-out objects, with the human ratings. Bars show the mean, and dots show individual participants and trials. Rationales are from one trial; we show one per pair of related attributes (e.g., hard and soft). Photographs and human ratings are adapted from PHAC-2~\cite{chu2015phac2}.}
    \label{fig:qualitative}
\end{figure}

We expect \methodname to serve as a kind of captioning tool that annotates robot training data with haptic ratings and rationales estimated from images and haptic signals. \autoref{fig:qualitative} shows example ratings and rationales for two held-out objects. The index card case looks rigid in the photograph, and the image-only model rated it as very hard and as neither moldable nor springy, citing its rigid look. The image + haptics model instead gave ratings close to the participants' on hard, soft, moldable, and springy, citing that the case gave way under pressure. For the art notebook, the image-only model underrated the hardness and smoothness. The image + haptics model raised both ratings toward the human ratings and cited a firm cover and a smooth surface in the haptic data. In both examples, the haptic signals moved the ratings closer to the human ratings, and the rationales cited cues in the haptic signals.
% JP: HapCap は、ロボットの学習データに、画像および触覚信号から推定した触感の評価値と根拠を付与する、一種のキャプションツールとして役立つことが想定される。\autoref{fig:qualitative} に、テスト対象の 2 物体についての評価値と根拠の例を示す。index card case は写真では硬そうに見え、画像のみのモデルは硬そうな見た目を根拠に、とても硬く、moldable でも springy でもないと評価した。一方、画像 + 触覚のモデルは、押すとケースがたわむことを根拠に、hard、soft、moldable、springy について参加者に近い評価を与えた。art notebook では、画像のみのモデルは硬さとなめらかさを低く見積もった。画像 + 触覚のモデルはこの 2 つの評価を人間の評価値の方へ引き上げ、根拠として触覚データに表れた硬い表紙となめらかな表面を挙げた。どちらの例でも、触覚信号によって評価値が人間の評価値に近づき、根拠も触覚信号に表れた手がかりを挙げた。

% JP: 図キャプション: テスト対象の 2 物体に対する HapCap (画像のみ) と HapCap (画像 + 触覚) の評価と根拠を、人間の評価値とともに示す。棒は平均を、点は各参加者と各試行を示す。根拠は 1 試行分であり、関連する属性の対 (例：hard と soft) ごとに 1 つを示す。写真と人間の評価値は PHAC-2 から改変して用いた。
% TODO: PHAC-2 の配布元でライセンス・利用条件を確認し、必要な表記があればキャプションに追加する

\section{DISCUSSION}
\label{sec:discussion}
\subsection{Q1: Advantage of Pretrained VLM Knowledge}
\label{subsec:discussion_q1}

% 優位の源は事前学習で得た触感の知識
The image-only comparison suggests that the advantage of \methodname comes from the knowledge that the base VLM acquired in pretraining. The prior estimators use a pretrained image encoder, yet \methodname (image only) outperformed all three of them on all four metrics, including the two that receive the haptic signals (Table~\ref{tab:exp1}). Pretraining on many images paired with language thus likely provides knowledge of how materials feel, beyond the visual features learned for object classification. We did not, however, separate the contribution of language from that of a stronger vision encoder.
% JP: 画像のみの比較から、HapCap の優位はベース VLM が事前学習で得た知識によると考えられる。既存の推定器は事前学習済みの画像エンコーダを用いているが、HapCap (画像のみ) はその 3 つすべてを 4 つの指標すべてで上回り、その中には触覚信号を入力とする 2 つが含まれる (Table~\ref{tab:exp1})。したがって、言語と対になった多くの画像による事前学習は、物体分類のために学習した視覚特徴を超えて、素材がどう感じられるかという知識をもたらしていると考えられる。ただし、言語の寄与と、より強力な視覚エンコーダの寄与とは切り分けていない。

% 大規模な知識を出発点とするため少ない評価データで足りる
Because \methodname starts from this knowledge, it likely needs fewer human ratings. Even without fine-tuning, the base VLM ranked the objects about as well as Visual CNN trained on all objects ($\rho = 0.47$ vs.\ $0.46$) but fell behind it in MAE ($0.68$ vs.\ $0.53$). Fine-tuning thus started from a ranking that was already partly correct and improved both the ranking and the scale of the estimates (\autoref{fig:data_efficiency}). This starting point likely explains why \methodname lost less performance than the prior estimators when the training data was reduced.
% JP: HapCap はこの知識から出発するため、必要な人間の評価値が少なくて済むと考えられる。fine-tune しなくても、ベース VLM は全物体で学習した Visual CNN と同程度に物体を順位付けしたが ($\rho$ は 0.47 対 0.46)、MAE では劣った (0.68 対 0.53)。したがって fine-tune は、既に部分的に正しい順位付けから出発し、順位付けと推定の尺度の両方を改善した (\autoref{fig:data_efficiency})。この出発点が、学習データを減らしたときに HapCap が既存の推定器ほど性能を落とさなかった理由と考えられる。

\subsection{Q2: What Fine-Tuning Corrects}
\label{subsec:discussion_q2}

% finetuningは主にスケールを補正している
Fine-tuning mainly corrected the scale of the ratings (MAE) where the base VLM already ranked the objects like humans ($\rho$), especially on hard and rough (\autoref{fig:per_attribute}). This suggests that the base VLM already knows from pretraining how objects compare in these attributes, and that fine-tuning mainly teaches it how the participants used the rating scale. On the thermal attributes, the base VLM did not rank the objects like humans in the zero-shot setting. Fine-tuning corrected the ranking on these attributes as well as the scale. Pretraining data may rarely describe how warm or cold a material feels to the touch.
% JP: fine-tune は、ベース VLM が既に人間と同じように物体を順位付けできていた ($\rho$) 属性、特に hard と rough では、主に評定の尺度 (MAE) を補正した (\autoref{fig:per_attribute})。これは、ベース VLM がこれらの属性で物体同士がどう比べられるかを事前学習から既に知っており、fine-tune は主に参加者が評定の尺度をどう使ったかを教えることを示唆する。一方、温冷の属性では、zero-shot のベース VLM は人間と同じようには物体を順位付けできていなかった。fine-tune は、これらの属性で尺度に加えて順位付けも補正した。事前学習のデータでは、素材に触れたときにどれだけ温かく、あるいは冷たく感じるかが記述されることが少ないのかもしれない。

% 触覚が加えた補正
The haptic signals added to this correction mainly on hard and moldable, which gave a small overall gain over the image-only variant (Table~\ref{tab:exp1}). They did not improve soft or springy, although these attributes also concern how an object deforms. On the thermal attributes, the haptic signals worsened all four metrics on cold and $\rho$ on warm, even though the sensor also records temperature. Because the image-only model already improved on these attributes, the material visible in the image likely conveys most of how warm or cold an object feels. The temperature signal would then have little to add. Alternatively, our haptic tokenizer may not preserve some of the signals well, such as temperature.
% JP: 触覚信号がこの補正に上乗せしたのは主に hard と moldable であり、これにより画像のみの変種に対して全体でもわずかな改善が得られた (Table~\ref{tab:exp1})。同じく物体の変形に関わる soft と springy は改善しなかった。温冷の属性では、センサは温度も記録しているにもかかわらず、触覚信号は cold で 4 つの指標すべてを、warm で $\rho$ を悪化させた。画像のみのモデルが既にこれらの属性で改善していたことから、物体がどれだけ温かく、あるいは冷たく感じられるかの大部分は画像に写った素材から読み取れると考えられる。そうであれば、温度信号が付け加えられる情報は少ない。あるいは、haptic tokenizer が温度などの一部の信号をうまく保持できていない可能性もある。

\subsection{Q3: Dependence on the Base VLM and Its Size}
% モデルの差
The estimates differed between base VLMs even after fine-tuning (Table~\ref{tab:exp3}), possibly because each model acquired different haptic knowledge in pretraining, although other differences between the models may also contribute. We compared only three base VLMs, too few to generalize, but among them, Qwen3-VL-8B performed best on most metrics after fine-tuning.
% JP: fine-tune 後も推定はベース VLM によって異なっていた (Table~\ref{tab:exp3})。これは各モデルが事前学習で得た触覚の知識が異なるためかもしれないが、モデル間のそれ以外の違いも影響している可能性がある。比較したベース VLM は 3 つだけで一般化できるほどではないが、少なくともその範囲では、fine-tune 後に Qwen3-VL-8B がほとんどの指標で最も優れていた。

% サイズと、Q1 の優位が成り立つ条件
Within Qwen3-VL, a larger base VLM improved $\rho$ after fine-tuning (\autoref{fig:size}), which may reflect more knowledge of haptic feel acquired in pretraining. Size alone does not explain the differences across model families, however. The larger Gemma (12B) and Llama (11B) did not outperform Qwen3-VL-8B on most metrics after fine-tuning (Table~\ref{tab:exp3}).
% JP: Qwen3-VL の中では、ベース VLM を大きくすると fine-tune 後の $\rho$ が改善した (\autoref{fig:size})。これは、大きなモデルほど事前学習で触感についての知識を多く獲得していることを反映している可能性がある。ただし、モデルファミリー間の差はサイズだけでは説明できない。Gemma (12B) と Llama (11B) は Qwen3-VL-8B より大きいが、fine-tune 後にほとんどの指標でこれを上回らなかった (Table~\ref{tab:exp3})。

\subsection{Limitations and Future Work}
\label{sec:limitations}

% 単一の小規模データセットでしか検証できていない
\subsubsection{Evaluation beyond a single small dataset}
We trained and evaluated \methodname only on PHAC-2, using $52$ objects that were each rated by $12$ participants. Our results may therefore be biased toward these objects and participants. Few other datasets pair object photographs and haptic signals with human ratings, and larger and more diverse datasets are still needed. It also remains to be tested whether the method can estimate attributes outside PHAC-2.
% JP: HapCap の学習と評価は PHAC-2 でのみ行い、それぞれ 12 名の参加者が評価した 52 物体を用いた。そのため、結果がこれらの物体と参加者に偏っている可能性がある。物体の写真および触覚信号を人間の評価値に対応づけたデータセットは他に少なく、より大規模で多様なデータセットが依然として必要である。また、PHAC-2 にない属性を本手法で推定できるかは、今後確かめる必要がある。

% 異なるセンサ構成に一般化するのはまだまだ難しい
\subsubsection{Transfer across haptic sensors}
Transfer to a different haptic sensor remains untested. The haptic tokenizer currently expects the channel layout and value ranges of the BioTac sensor in PHAC-2. Aligning the signals of different sensors to a common representation before the encoder may remove this limitation. Another option is to train on data from many kinds of sensor and learn a representation that generalizes across them.
% JP: 異なる触覚センサへの転用は、まだ確かめていない。haptic tokenizer は現状、PHAC-2 の BioTac センサのチャネル構成と値の範囲を前提としている。エンコーダに入る前に異なるセンサの信号を共通の表現へそろえれば、この制約を取り除ける可能性がある。もう 1 つの方法は、多様なセンサのデータで学習し、センサをまたいで汎化する表現を獲得することである。

\section{CONCLUSION}
% 提案内容：大規模事前学習 VLM の触知覚を少数の人間評価で補正する
We presented \methodname, a human haptic attribute estimator built on a large-scale pretrained VLM. With a small number of human ratings, \methodname corrects the knowledge of the VLM about the feel of objects toward human haptic perception. A frozen time-series foundation model encodes the haptic signals into tokens that the VLM reads together with the object image.
% JP: 本論文では、大規模事前学習済みの VLM を基にした人間の触覚属性推定モデル HapCap を提案した。HapCap は、VLM が持つ物体の感触についての知識を、少数の人間の評価値によって人間の触知覚へ向けて補正する。凍結した時系列基盤モデルが触覚信号を token へ符号化し、VLM はそれを物体の画像とともに読み取る。

% 実験結果：少ない学習データでも精度よく推定できるということと、モデルサイズによる改善
On PHAC-2, \methodname outperformed all prior estimators trained on the same small training set on all four metrics. Against Visual-Haptic CNN, it reduced the MAE from $0.45$ to $0.42$. With half of the training data, it still performed on par with Visual-Haptic CNN trained on all of it. In addition, enlarging the base VLM from 2B to 8B within Qwen3-VL improved $\rho$ from $0.53$ to $0.61$ without additional training data. If future base VLMs acquire more knowledge of haptic feel in pretraining, \methodname may estimate human ratings more accurately without collecting more of them.
% JP: PHAC-2 において、HapCap は同じ少量の学習データで学習した既存の推定器を 4 つの指標すべてで上回った。Visual-Haptic CNN に対しては、MAE を 0.45 から 0.42 に下げた。学習データを半分にしても、全データで学習した Visual-Haptic CNN と同等の性能を示した。加えて、Qwen3-VL のベース VLM を 2B から 8B に大きくすると、学習データを増やさずに $\rho$ が 0.53 から 0.61 に改善した。今後のベース VLM が事前学習で触感についてより多くの知識を獲得すれば、HapCap は人間の評価値を追加で集めることなく、それをより正確に推定できる可能性がある。

% 締め：データ収集の難しさに対する示唆
Although haptic ratings are hard to collect at scale, our results on PHAC-2 suggest that correcting a pretrained model with a few of them can bring its estimates closer to human ratings.
% JP: 触覚の評価値は大規模に集めるのが難しいが、PHAC-2 での本研究の結果は、事前学習済みのモデルを少数の評価値で補正することで、その推定を人間の評価値へ近づけられることを示唆する。

%%%%%%%%%%%%%%%%%%%%%%%%%%%%%%%%%%%%%%%%%%%%%%%%%%%%%%%%%%%%%%%%%%%%%%%%%%%%%%%%

% Appendices should appear before the acknowledgment.
% \input{acknowledgement}

\balance

% References

\bibliographystyle{IEEEtran}
\bibliography{IEEEabrv, reference}

\end{document}